\documentclass[letterpaper]{article} 
\usepackage{aaai2027}  
\usepackage[hyphens]{url}  
\usepackage{graphicx} 
\usepackage{natbib}  
\usepackage{caption} 
\usepackage{algorithm}
\usepackage{algorithmic}

\usepackage{amssymb}
\usepackage{amsmath}
\usepackage{multirow}

\usepackage{newfloat}
\usepackage{listings}
\DeclareCaptionStyle{ruled}{labelfont=normalfont,labelsep=colon,strut=off} 
\floatstyle{ruled}
\newfloat{listing}{tb}{lst}{}
\floatname{listing}{Listing}

\usepackage{booktabs}

\title{WanDrive: Factorized Conditioning for Multi-View Driving Video Generation}
\author{
    Zihang Li\textsuperscript{\rm 1,\rm 2},
    Qian Ye\textsuperscript{\rm 2},
    Zhen Wang\textsuperscript{\rm 2},
    Rongshen Hu\textsuperscript{\rm 1},
    Xiaoqiang Li\textsuperscript{\rm 1}\corresponding
}
\affiliations{
    \textsuperscript{\rm 1}School of Computer Engineering and Science, Shanghai University\\
    \textsuperscript{\rm 2}Jingshuo Data Technology \\
    zhli@shu.edu.cn, qian.ye@weride.ai, zhen.wang@weride.ai, hrssssss777@shu.edu.cn, xqli@shu.edu.cn

}

\begin{document}

\maketitle

\begin{abstract}
Controllable multi-view driving video generation requires integrating textual semantics, camera geometry, object motion, and road topology, which differ in how they are represented and where they guide generation. Existing methods often process these heterogeneous conditions through shared cross-attention or a unified ControlNet, which may cause cross-condition interference and expensive model adaptation. To alleviate this limitation, we propose WanDrive, a factorized conditioning framework that matches each condition to its representation, interaction mechanism, and injection scope. Text and camera tokens are accessible to every transformer block, while a lightweight controller injects structured controls only once at an intermediate block. Specifically, image-aligned layouts modulate video features through a dense residual branch, object tracks guide video features through attention local to each frame and view, and HD maps are retrieved from a visibility-filtered ego-centric BEV memory. This design limits disruption to the pretrained video prior while improving visual quality and control fidelity. Under the same backbone, initial frame, conditioning inputs, and training protocol, WanDrive achieves an $\mathrm{FVD}_{\mathrm{multi}}$ of 12.3 and outperforms shared cross-attention and unified ControlNet baselines. Compared with the latter, it uses 98.4\% fewer additional parameters and 27.6\% less peak training memory.
\end{abstract}

\begin{links}
    \link{Project Page}{https://tealcloud.github.io/WanDrive}
\end{links}

\section{Introduction}
Autonomous-driving world models \cite{xia2026drivelaw, yan2026causaldrive} rely on large-scale and diverse driving videos to learn realistic spatiotemporal evolution. However, real-world data collection and annotation are costly, while available datasets provide limited coverage of rare or safety-critical events. Accordingly, controllable driving video generation has emerged as a scalable approach to synthesizing multi-view observations under structured scene specifications.

Unlike generic video generation, driving video generation imposes stricter requirements. Beyond visual realism and temporal coherence, it must maintain geometric consistency across synchronized cameras and faithfully follow structured controls specifying dynamic agents and road topology. 
Existing methods have made significant progress toward these goals. Early approaches \cite{gao2024magicdrive, li2024drivingdiffusion, wen2024panacea, wang2024driving} address these challenges through cross-view interaction, cascaded generation, and dense geometry conditioning. With the transition to DiT backbones, recent methods \cite{wu2025drivescape, gao2025magicdrive, lu2024seeing} further improve scalability and controllability through stronger spatio-temporal-view modeling and dedicated condition-alignment modules.

\begin{figure}[t]
    \centering
    \includegraphics[width=\columnwidth]{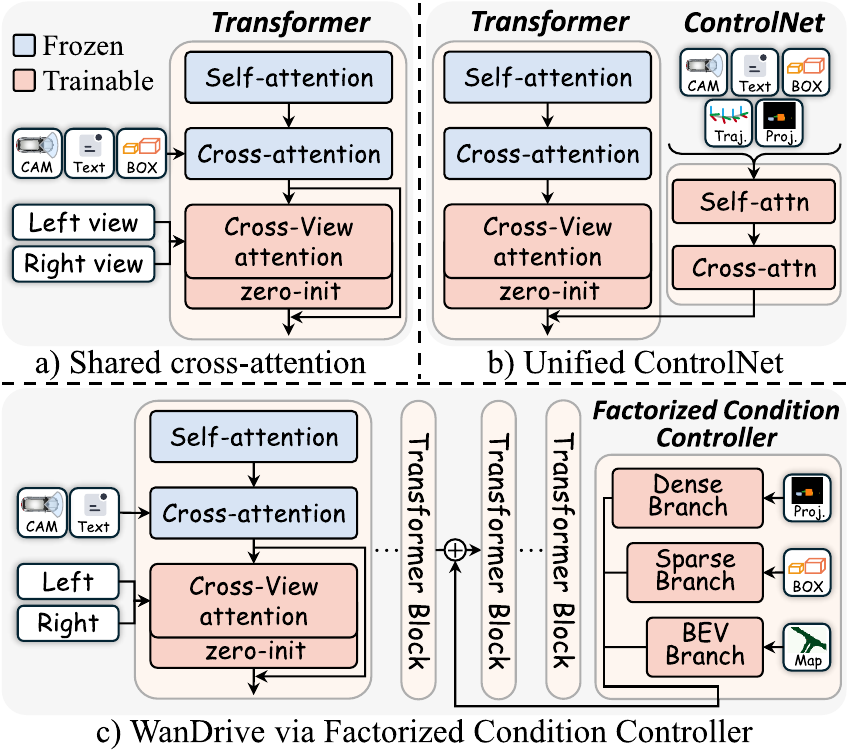}
    \caption{Comparison of conditioning paradigms. Existing approaches commonly aggregate conditions through a) shared cross-attention or b) a unified ControlNet-style branch. c) WanDrive retains global guidance while processing other conditions through structure-matched branches.}
    \label{fig:teaser}
\end{figure}

Despite these advances, a more fundamental challenge lies in designing appropriate interfaces between heterogeneous conditions and the video generator. As illustrated in Fig.~\ref{fig:teaser}(a-b), representative designs either aggregate multiple conditions through a shared cross-attention interface or process them using a common ControlNet-style \cite{zhang2023adding} branch. Although effective, both paradigms largely reuse the same interaction and injection mechanism for heterogeneous conditions. For instance, DiVE \cite{jiang2026dive} incorporates text, objects, and camera parameters through unified cross-attention, while Cosmos \cite{ren2025cosmos} aligns conditions using a unified ControlNet module. Such unified interfaces simplify condition injection, but may obscure the distinct spatial, temporal, and geometric structures of different conditions. Recognizing this limitation, recent work has begun to specialize condition pathways. For example, X-World \cite{zheng2026x} reduces cross-condition interference through separate cross-attention branches for text, dynamic agents, and static road elements. 

Based on this insight, we propose WanDrive, as shown in Fig.~\ref{fig:teaser}(c), a factorized conditioning framework for controllable multi-view driving video generation. WanDrive factorizes conditioning at two levels. First, it matches structured controls with their native information units and interactions: image-aligned grids use residual modulation, persistent objects use frame-view-local attention, and metric road topology is retrieved from calibrated BEV memory. Second, it separates their injection scopes: global text and indexed camera tokens remain accessible to all backbone cross-attention layers, whereas structured controls are injected once at an intermediate layer to preserve the pretrained video prior. Neighboring-view cross-attention further exchanges visual information across synchronized cameras. Under the same pretrained backbone, conditioning inputs, and training protocol, WanDrive improves generation quality and condition compliance while achieving comparable or better controllability than a unified ControlNet with only a small fraction of its additional parameters and lower training memory.

Our contributions are summarized as follows:
\begin{itemize}
    \item We propose WanDrive, a factorized conditioning framework that specializes the representation, interaction, and injection scope of heterogeneous driving conditions.

    \item We develop a Factorized Condition Controller that handles image-aligned layouts, object tracks, and road topology through three structure-matched branches.

    \item Extensive experiments on nuScenes show that WanDrive improves generation quality and controllability, achieving an $\mathrm{FVD}_{\mathrm{multi}}$ of 12.3 with the initial frame while using 98.4\% fewer additional parameters than a ControlNet.
\end{itemize}

\section{Related Work}

\subsection{Controllable Diffusion Video Generation}
Diffusion models \cite{ho2020denoising,rombach2022high} have become a standard foundation for high-quality image and video synthesis. Diffusion Transformers (DiT) \cite{peebles2023scalable} further replace convolutional denoisers with scalable transformer backbones and have become widely adopted in large video generation systems. Among recent open video foundation models, Wan \cite{wan2025wan} combines large-scale pretraining with latent diffusion-transformer architectures and provides a strong generative prior for downstream adaptation. To introduce additional control, ControlNet \cite{zhang2023adding} attaches a trainable side branch to a frozen diffusion backbone, while ControlNeXt \cite{peng2024controlnext} reduces the adaptation cost through lightweight condition encoders. Building on these advances, WanDrive adapts a pretrained video DiT and targets driving conditions with diverse structural forms to generate highly realistic and controllable driving scenarios.

\subsection{Multi-View Driving Video Generation}
Controllable driving scene generation has progressed from multi-view image synthesis toward longer video generation. Early methods \cite{gao2024magicdrive,li2024drivingdiffusion,wen2024panacea} establish multi-view consistency and structural control through cross-view interaction, cascaded generation, and dense geometry conditioning. More recent DiT-based approaches further improve scalability and controllability: DriveScape \cite{wu2025drivescape} introduces bidirectional condition alignment, UniMLVG \cite{chen2025unimlvg} adopts multi-stage and multi-task training, MagicDrive-V2 \cite{gao2025magicdrive} develops spatial-temporal condition encoding for 3D-VAE latents, and CogDriving \cite{lu2024seeing} combines holistic 4D attention with a lightweight BEV controller.

Several recent works have begun to specialize the processing of heterogeneous driving conditions. Genesis \cite{guo2026genesis} uses modality-specific pathways for video and LiDAR reconstruction. X-World \cite{zheng2026x} uses decoupled cross-attention for heterogeneous controls, and VistaGEN \cite{chen2026vistagen} combines vision-language conditioning with iterative object refinement. PerLDiff \cite{zhang2025perldiff}
uses separate perspective-layout attention for scene and object control
in multi-view image synthesis, while DriveArena \cite{yang2025drivearena}
uses ControlNet with projected layouts in a closed-loop simulator. These studies explore different ways to encode and inject driving conditions into a generative model. This motivates jointly designing the representation, interaction, and injection scope for each condition. WanDrive addresses this question by matching dense layouts, persistent agents, and metric road topology with structure-specific interactions, while separating all-layer access for global context from the single-layer injection of structured controls.

\begin{figure*}
    \centering
    \includegraphics[width=\linewidth]{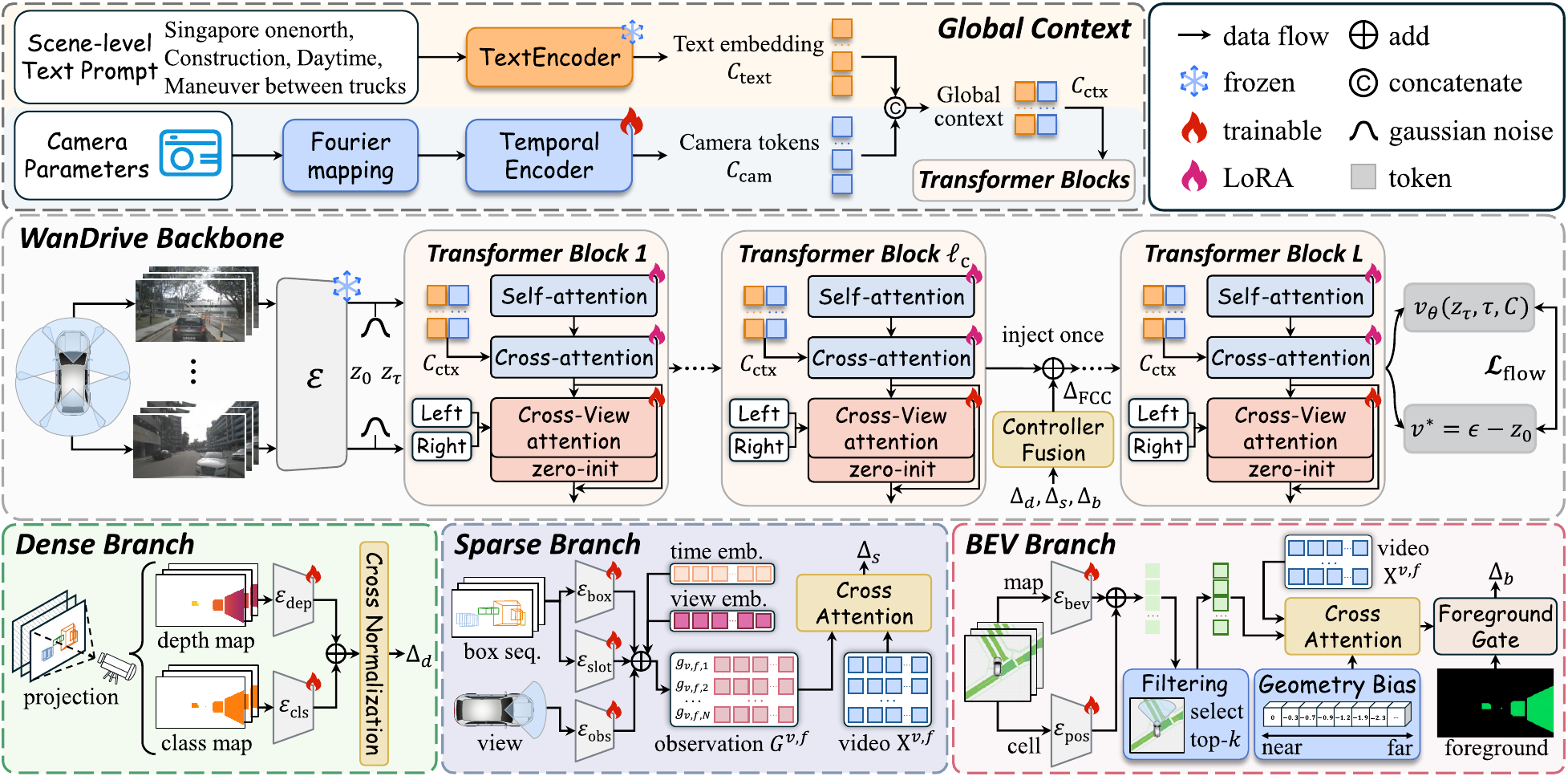}
    \caption{Overview of WanDrive. Text and camera parameters form global context supplied to every transformer block. At block $\ell_c$, the Factorized Condition Controller processes image-aligned layouts, persistent object tracks, and metric road topology through dense, sparse, and BEV branches. Their residuals are fused as $\Delta_{\mathrm{FCC}}$ and injected once into the backbone. Neighboring-view attention maintains cross-view consistency, and the model is optimized using latent flow matching.}
    \label{fig:framework}
\end{figure*}

\section{Preliminary}
\subsection{Problem Formulation}

This work focuses on multi-view driving video generation. For each driving scene, the model is conditioned on a textual description and a sequence of structured scene specifications: 
\begin{equation}
\mathcal{C} = \{ \mathrm{y},\{\mathbf{M}_t,\mathbf{B}_t,\mathbf{P}_t\}_{t=1}^{T} \},
\end{equation}
where $\mathrm{y}$ denotes a scene-level textual description. $\mathbf{M}_t \in \{0,1\}^{H_{\mathrm{m}}\times W_{\mathrm{m}}\times C_m}$ is an ego-centric BEV raster at frame $t$, with $C_m$ semantic channels. $\mathbf{B}_t = \{\left(\mathbf{b}_{i,t},c_i,\iota_i\right)\}_{i=1}^{N_t}$ represents the 3D bounding boxes for $N_t$ valid objects at frame $t$, where ${\mathbf{b}_{i,t}\in\mathbb{R}^{8\times3}}$ contains the eight corners of the $i$-th box, $c_i$ is its semantic category, and $\iota_i$ is its clip-level track identity. The calibrated camera condition is ${\mathbf{P}}_t=\{{\mathbf{K}}_{v,t}, {\mathbf{R}}_{v,t}, {\mathbf{T}}_{v,t}\}_{v=1}^{V}$, where $\mathbf{K}_{v,t} \in \mathbb{R}^{3\times3}$ is the intrinsic matrix and
$(\mathbf{R}_{v,t},\mathbf{T}_{v,t})$ denotes the extrinsic transformation for camera $v$ at frame $t$. 

Let $I_{v,t}\in\mathbb{R}^{H\times W\times 3}$ denote the image captured by camera $v$ at frame $t$. Given these conditions, the model generates a synchronized multi-view video: 
\begin{equation}
\mathcal{I}_{1:T} = \left\{ I_{v,t} \right\}_{v=1,t=1}^{V,T},
\end{equation}

WanDrive supports both initial-frame-conditioned and condition-only generation. With an initial multi-view observation
$\mathcal{I}_1=\{I_{v,1}\}_{v=1}^{V}$, the conditional distribution is $p_\theta \left(\mathcal{I}_{2:T} \mid \mathcal{I}_1,\mathcal{C}\right)$. 
Without an initial observation, the model generates the complete sequence according to $p_\theta \left(\mathcal{I}_{1:T} \mid \mathcal{C}\right)$.

\subsection{Video Latent Flow-Matching Training}
WanDrive follows the latent flow-matching objective of the pretrained video generator. Given a multi-view video sample $\mathbf{x}_0 \in \mathbb{R}^{V\times T\times H\times W\times 3}$, a pretrained spatio-temporal variational autoencoder (VAE) from Wan2.2-TI2V-5B \cite{wan2025wan}
$\mathcal{E}_{\mathrm{vae}}$ maps the video into the latent space $\mathbf{z}_0 =\mathcal{E}_{\mathrm{vae}}(\mathbf{x}_0)$, where $\mathbf{z}_0 \in
\mathbb{R}^{V\times F\times h\times w\times c}$. We then sample a timestep $\tau\sim\mathcal{U}(0,1)$ and Gaussian noise $\epsilon$ to construct the interpolated latent:
\begin{equation}
\mathbf{z}_{\tau} = (1-\tau)\mathbf{z}_0 + \tau\boldsymbol{\epsilon}, \quad 
\boldsymbol{\epsilon} \sim \mathcal{N}(\mathbf{0},\mathbf{I}).
\end{equation}

The corresponding velocity target is $v^\star = \boldsymbol{\epsilon} - \mathbf{z}_0$. Conditioned on $\mathcal{C}$, WanDrive predicts the velocity field
$v_{\theta}(\mathbf{z}_\tau,\tau,\mathcal{C})$, and is optimized by:
\begin{equation}
\mathcal{L}_{\mathrm{flow}} = \left\| v_\theta(\mathbf{z}_\tau,\tau,\mathcal{C}) -v^\star \right\|_2^2.
\end{equation}

For image-to-video training, the initial latent frame remains clean, assigned a zero diffusion-time embedding, and excluded from the loss. All synchronized views from the same scene share the same sampled diffusion timestep.

\section{Method}

As shown in Fig.~\ref{fig:framework}, this section presents WanDrive and its factorized conditioning design. We first describe the global text-camera context path, which supplies semantic and calibrated geometric context to every transformer block. We then introduce the Factorized Condition Controller, where dense maps, sparse tracks, and ego-centric BEV maps are fused into a single intermediate residual. Finally, following prior work, we employ neighboring-view cross-attention to exchange visual information among synchronized cameras. 

\subsection{Global Text-Camera Context}
Text and camera parameters describe the global semantic and geometric context of the target scene. These conditions influence the entire video and are therefore injected into every transformer block through the cross-attention module.

\paragraph{Text context}
Given a text description $\mathrm{y}$, text embeddings are encoded by a pretrained text encoder $\mathcal{E}_\mathrm{text}$ and projected to the transformer hidden dimension via a projector $\mathcal{P}_{\mathrm{text}}$:
\begin{equation}
\mathbf{C}_{\mathrm{text}} = \mathcal{P}_{\mathrm{text}}
\bigl(\mathcal{E}_{\mathrm{text}}(\mathrm{y})\bigr).
\end{equation}

This text condition is shared across all synchronized camera views and frames, providing global semantic guidance.

\paragraph{Camera context}
The calibrated camera condition at frame $t$ is
$\mathbf{P}_{t}=\{\mathbf{K}_{v,t},\mathbf{R}_{v,t},\mathbf{T}_{v,t}\}_{v=1}^{V}$.
We first vectorize each calibration and lift it to a frequency space:
\begin{equation}
\begin{aligned}
\mathbf{p}_{v,t} &= \left[ \mathrm{vec}(\mathbf{K}_{v,t}); \mathrm{vec}(\mathbf{R}_{v,t});\mathbf{T}_{v,t}\right], \\
\mathbf{e}^{\mathrm{cam}}_{v,t} &= \mathcal{P}_{\mathrm{cam}} \bigl(\phi(\mathbf{p}_{v,t})\bigr),
\end{aligned}
\end{equation}
where $\phi(\cdot)$ is a Fourier feature mapping and
$\mathcal{P}_{\mathrm{cam}}$ projects the parameters to the transformer dimension. 

Each camera sequence is processed by a temporal self-attention encoder and aligned with the $F$ latent frames to get $\overline{\mathbf{e}}^{\mathrm{cam}}_{v,f}$. The resulting tokens are flattened over frames and views to form
$
\mathbf{C}_{\mathrm{cam}} = \left[ \overline{\mathbf{e}}^{\mathrm{cam}}_{v,f}
\right]_{v=1,f=1}^{V,F} \in \mathbb{R}^{B\times(FV)\times D}.
$

We concatenate them with the text tokens to obtain the global context $\mathbf{C}_{\mathrm{ctx}} = [\mathbf{C}_{\mathrm{text}};\mathbf{C}_{\mathrm{cam}}]$, and provide the resulting context to the backbone cross-attention layers.

\subsection{Factorized Condition Controller}

The Factorized Condition Controller (FCC) processes three structured controls: dense class-depth maps, sparse object tracks, and dynamic ego-centric BEV maps. Rather than converting them into one shared condition representation, each branch preserves the primitive structure of its input and performs a compatible interaction with the video features. The resulting updates are projected into the shared video-token space and fused into a single residual.

\paragraph{Dense Branch} It provides direct view-space guidance for foreground placement and approximate depth. For each frame, the 3D boxes in $\mathbf{B}_{t}$ are projected into every camera using $\mathbf{P}_{t}$, producing a semantic class map $\mathbf{D}_\mathrm{cls} \in \{0,\ldots,C_{\mathrm{cls}}\}^{V\times T\times H\times W}$ and a depth map $\mathbf{D}_\mathrm{dep} \in \mathbb{R}^{V\times T\times H\times W}$. For overlapping projections, the front-most valid box determines the class and depth at each pixel. Two lightweight spatio-temporal encoders extract semantic and depth features, which are aligned with the video tokens:
\begin{equation}
\mathbf{F}_{\mathrm{dense}} = \mathcal{E}_{\mathrm{cls}}(\mathbf{D}_{\mathrm{cls}})
+ \mathcal{E}_{\mathrm{dep}}(\mathbf{D}_{\mathrm{dep}}).
\end{equation}

Following ControlNeXt \cite{peng2024controlnext}, Cross Normalization reduces the distribution mismatch between the condition and video features $\mathbf{X}$, and an output projection $\mathcal{P}_d$ then produces the dense residual:
\begin{equation}
\Delta_d = \mathcal{P}_d \bigl( \mathrm{CrossNorm}(\mathbf{F}_{\mathrm{dense}},\mathbf{X})
\bigr).
\end{equation}

Since the dense conditions are spatially aligned with the video representation, this branch uses direct residual modulation rather than token retrieval. It primarily determines where visual content should appear in each camera view.

\begin{table*}[!htbp]
    \centering
    \setlength{\tabcolsep}{5.6pt}
    \begin{tabular}{l c|c|c|c|c|c|c}
        \toprule
        \textbf{Method}   & \textbf{Venue} & \textbf{Gen. Mode} & \textbf{Gen. Type} & \textbf{Resolution} & \textbf{Eval. frames} & $\mathbf{FVD}_{\mathrm{multi}}\downarrow$ & $\mathbf{FID}_{\mathrm{multi}}\downarrow$ \\
        \midrule

        BEVGen            & RAL'24  & w/o initial frame & Image & 224 $\times$ 400 & 1  &   --   & 25.54 \\
        MagicDrive        & ICLR'24 & w/o initial frame & Image & 224 $\times$ 400 & 1  &   --   & 16.20 \\
        MagicDrive-V2     & ICCV'25 & w/o initial frame & Image & 224 $\times$ 400 & 1  &   --   & 20.91 \\
        \midrule

        MagicDrive-V2     & ICCV'25 & w/o initial frame & Video & 224 $\times$ 400 & 16 & 94.8 & -- \\
        DriveDreamer-2    & AAAI'25 & w/o initial frame & Video & 256 $\times$ 448 & 8  & 105.1  & 25.00 \\
        DiVE              & TMM’26  & w/o initial frame & Video & 480 $\times$ 854 & 16 & \underline{68.4}  & \textbf{7.14} \\

        \textbf{WanDrive} &  Ours   & w/o initial frame & Video & 256 $\times$ 448 & 16 & \textbf{59.3} &  \underline{11.38}    \\
        WanDrive\textdagger &  Ours   & w/o initial frame & Video & 256 $\times$ 448 & 61 & 93.0 &  --    \\
        \midrule

        UniMLVG           & ICCV’25 & w/ three frames   & Video & 256 $\times$ 448 & 16 & 36.1 & 5.80  \\
        DriveScape        & CVPR'25 & w/ initial frame  & Video & 576 $\times$ 1024& 8  & 76.4 & 8.34  \\
        DriveDreamer-2    & AAAI'25 & w/ initial frame  & Video & 256 $\times$ 448 & 8  & 55.7 & 11.20 \\
        WorldSplat        & ICLR’26 & w/ initial frame  & Video & 424 $\times$ 800 & 17 & \underline{16.6} & \underline{4.14}  \\

        \textbf{WanDrive} &  Ours   & w/ initial frame  & Video & 256 $\times$ 448 & 16 & \textbf{12.3} & \textbf{3.20}\\
        WanDrive\textdagger &  Ours   & w/ initial frame  & Video & 256 $\times$ 448 & 61 & 25.6 & -- \\
        \bottomrule
    \end{tabular}
    \caption{Quantitative comparison of driving scenario generation methods evaluated on the nuScenes validation set. Results are quoted from the corresponding papers. The best results are in bold, and the second-best results are underlined. \textdagger:full-sequence.}
    \label{tab:generation_comparison}
\end{table*}

\paragraph{Sparse Branch} It represents dynamic agents as persistent object tracks. Given the box sequence $\{\mathbf{B}_t\}_{t=1}^{T}$, boxes sharing the same clip-local identifier $\iota_i$ are grouped into trajectory $i$. Each valid box $\mathbf{b}_{i,t}$ is encoded using its 3D geometry and temporal displacement, together with the category $c_i$ and a time embedding. A temporal transformer produces the frame-dependent state $\mathbf{s}_{i,t}$. We summarize the valid states of each trajectory as a shared identity anchor:
\begin{equation}
\mathbf{r}_i = \mathcal{P}_{\mathrm{trk}}
\bigl(\mathrm{MaskedMean}_{t}(\mathbf{s}_{i,t}) + \mathcal{E}_{\mathrm{slot}}(\iota_i)\bigr),
\end{equation}
where $\mathcal{E}_{\mathrm{slot}}$ is a clip-local slot embedding used only to distinguish different tracks within the same scene, and $\mathcal{P}_{\mathrm{trk}}$ projects the result to the backbone dimension.

For camera-dependent grounding, we project each valid box into view $v$ and extract normalized 2D geometry, depth, truncation, and visibility attributes:
\begin{equation}
\mathbf{o}_{v,t,i} = \Pi \left( \mathbf{b}_{i,t}; \mathbf{K}_{v,t},\mathbf{R}_{v,t},\mathbf{T}_{v,t} \right), 
\end{equation}
where $\Pi(\cdot)$ returns visibility and projected 2D geometry. The corresponding observation token is:
\begin{equation}
\mathbf{g}_{v,t,i} = \mathbf{r}_i + \mathbf{s}_{i,t} + \mathcal{E}_{\mathrm{obs}} \left( \mathbf{o}_{v,t,i} \right) + \mathbf{e}^{\mathrm{time}}_{t} + \mathbf{e}^{\mathrm{view}}_{v}, 
\end{equation}
where $\mathbf{e}^{\mathrm{time}}_{t}$ and $\mathbf{e}^{\mathrm{view}}_{v}$ denote the temporal and camera-view embeddings. After temporal alignment, observations associated with view $v$ and latent frame $f$ are collected as $\mathbf{G}^{v,f}=[\mathbf{g}_{v,f,1},\ldots,\mathbf{g}_{v,f,N_o}]\in\mathbb{R}^{N_o\times D}$. The video tokens $\mathbf{X}$ query only the object observations from the same view and latent frame:
\begin{equation}
\Delta_{\mathrm{s}}^{v,f} = \mathcal{P}_{\mathrm{s}} \left( \operatorname{Attn} \left( \mathbf{X}^{v,f}, \mathbf{G}^{v,f}, \mathbf{G}^{v,f}; \mathbf{M}_{\mathrm{obj}}^{v,f} \right) \right),
\end{equation}
where $\mathbf{M}_{\mathrm{obj}}^{v,f}$ masks padded and invisible observations. 

The shared anchor associates the same track across cameras and time, while the state and observation terms provide frame- and view-dependent geometric evidence. 

\paragraph{BEV Branch} It supplies road-topology guidance in a metric coordinate system. Its input is the ego-centric HD map sequence $\{\mathbf{M}_t\}_{t=1}^{T}$, where each raster is centered and oriented according to the ego pose at the corresponding frame. After alignment with the $F$ latent video frames, each map $\mathbf{M}^{f}$ is independently encoded by a lightweight 2D CNN: 
$\mathbf{F}_{\mathrm{bev}}^{f} = \mathcal{E}_{\mathrm{bev}} \left( \mathbf{M}^{f} \right)
\in \mathbb{R}^{H_{\mathrm{m}}'\times W_{\mathrm{m}}' \times C_{\mathrm{m}}}$.

Let $\mathbf{f}_{m}^{f}\in\mathbb{R}^{C_{\mathrm{m}}}$ denote the feature of BEV cell $m$, whose center has metric coordinate $(x_m,y_m)$ in the current ego frame. Its memory token is:
\begin{equation}
\mathbf{h}_{\mathrm{bev},m}^{f} = \mathcal{P}_{\mathrm{bev}}
\bigl( \mathbf{f}_{m}^{f} + \mathcal{E}_{\mathrm{pos}} \left( x_m,y_m \right) \bigr),
\end{equation}
where $\mathcal{E}_{\mathrm{pos}}$ is a Fourier positional encoder and $\mathcal{P}_{\mathrm{bev}}$ projects the feature to the dimension $D$. 

For each view $v$, the ground-plane cells are projected into the image. Cells with negative camera depth or projections outside the image are removed, and at most $K$ nearby cells are
retained. Their tokens form the view- and frame-specific memory $\mathbf{H}_{\mathrm{bev}}^{v,f}=\left[\mathbf{h}_{\mathrm{bev},m}^{f}\right]_{m\in\mathcal{S}^{v,f}}\in\mathbb{R}^{K\times D}$, where $\mathcal{S}^{v,f}$ denotes the retained cell indices.

Since camera-level filtering does not provide fine-grained query-cell correspondence, we introduce a geometry bias:
\begin{equation}
\mathbf{B}_{\mathrm{geo}}^{v,f}[q,m] = -\lambda_{\mathrm{geo}}d^{2}
\left( \mathbf{r}_{q}^{v,f}, \mathbf{p}_{m} \right),
\quad m\in\mathcal{S}^{v,f},
\end{equation}
where $\mathbf{r}_{q}^{v,f}$ is the camera ray associated with video token $q$, $\mathbf{p}_{m}=(x_{m},y_{m},0)^{\top}$, and $d(\cdot,\cdot)$ denotes
point-to-ray distance. The video tokens retrieve topology features by:
\begin{equation}
    \widetilde{\Delta}_{\mathrm{bev}}^{v,f} = \mathrm{Attn}
    \left( \mathbf{X}^{v,f}, \mathbf{H}_{\mathrm{bev}}^{v,f}, \mathbf{H}_{\mathrm{bev}}^{v,f};\mathbf{B}_{\mathrm{geo}}^{v,f}, \mathbf{M}_{\mathrm{pad}}^{v,f} \right),
\end{equation}
where $\mathbf{M}_{\mathrm{pad}}^{v,f}$ masks padded memory entries.
To prevent static road guidance from affecting foreground objects, a foreground-aware gate is applied:
\begin{equation}
\begin{aligned}
\mathbf{G}_{\mathrm{bev}}^{v,f} &= \sigma \left( \mathcal{G} \left( [\mathbf{X}^{v,f},\mathbf{p}_{\mathrm{fg}}^{v,f}] \right) - \beta\mathbf{p}_{\mathrm{fg}}^{v,f} \right), \\
\Delta_{\mathrm{bev}}^{v,f} &= \mathcal{P}_{\mathrm{bev}}^{\mathrm{out}} \left( \mathbf{G}_{\mathrm{bev}}^{v,f} \odot \widetilde{\Delta}_{\mathrm{bev}}^{v,f} \right),
\end{aligned}
\end{equation} 
where $\mathbf{p}_{\mathrm{fg}}^{v,f}$ is derived from the class map, $\mathcal{G}$ is a lightweight gating network, and $\beta$ controls foreground suppression. 

This per-frame dynamic ego-centric memory retains the HD map in metric space, while calibrated filtering and geometry-biased retrieval provide view-relevant topology without rasterizing the map into a camera-view mask.

\paragraph{Controller Fusion and Injection} 
The sparse and BEV updates are reassembled into the original video-token order, yielding $\Delta_{s}$ and $\Delta_{b}$. Since the branches have completed their respective alignment or retrieval operations, their outputs can be fused in the common video-feature space:
\begin{equation}
\Delta_{\mathrm{FCC}} = \alpha_d\Delta_d + \alpha_s\Delta_s + \alpha_b\Delta_b,
\end{equation}
where $\alpha_d$, $\alpha_s$, and $\alpha_b$ are learnable scalar gates initialized to small values. This fusion does not combine the original heterogeneous conditions; it combines only their video-aligned updates after branch-specific interaction. The resulting residual is injected once at an intermediate transformer layer $\ell_c$:
\begin{equation}
\mathbf{X}^{\ell_c} \leftarrow \mathbf{X}^{\ell_c} + \Delta_{\mathrm{FCC}}.
\end{equation}

Initializing these gates to small values keeps the initial model close to the pretrained generator while allowing gradients to reach all controller branches. In contrast to the global text-camera context, the FCC limits repeated perturbation by structured controls and reduces additional computation.

\subsection{Structured Cross-View Interaction}

Following prior methods \cite{gao2024magicdrive,gao2025magicdrive}, we insert cross-view attention into each transformer block. Specifically, the tokens of a target view $v$ attend to those from its neighboring-camera set $\mathcal{N}(v)$:
\begin{equation}
\mathbf{A}_v = \sum_{u\in\mathcal{N}(v)}
\mathrm{Attn}\left(\mathbf{X}_v,\mathbf{X}_u,\mathbf{X}_u\right).
\end{equation}
The result $\mathbf{A}_v$ is projected and added to the target-view features. The cross-view attention is applied independently at each latent frame and is restricted to adjacent cameras.

\begin{table}[t]
    \centering
    \setlength{\tabcolsep}{8pt}
    \renewcommand{\arraystretch}{1.1}
    \begin{tabular}{l|cc}
        \toprule
        \textbf{Method} & \textbf{mIoU$\uparrow$} & \textbf{mAP$\uparrow$} \\
        \midrule
        MagicDrive \cite{gao2024magicdrive}      & 18.34 & 11.86 \\
        UniMLVG \cite{chen2025unimlvg}           & \underline{28.13} & 12.42 \\
        MagicDrive-V2 \cite{gao2025magicdrive}   & 20.40 & \underline{18.17} \\
        MagicDrive-3D \cite{gao2026magicdrive3d} & 18.27 & 12.05 \\
        \midrule

        \textbf{WanDrive}     & \textbf{31.94} & \textbf{20.35} \\
        WanDrive\textdagger      & 34.63 & 24.22 \\
        \bottomrule
    \end{tabular}
    \caption{Quantitative comparison of video-based controllability under the W-CODA protocol, evaluated on BEV segmentation and 3D object detection. \textdagger: w/ initial frame.}
    \label{tab:controllability}
\end{table}

\begin{figure*}
    \centering
    \includegraphics[width=\linewidth]{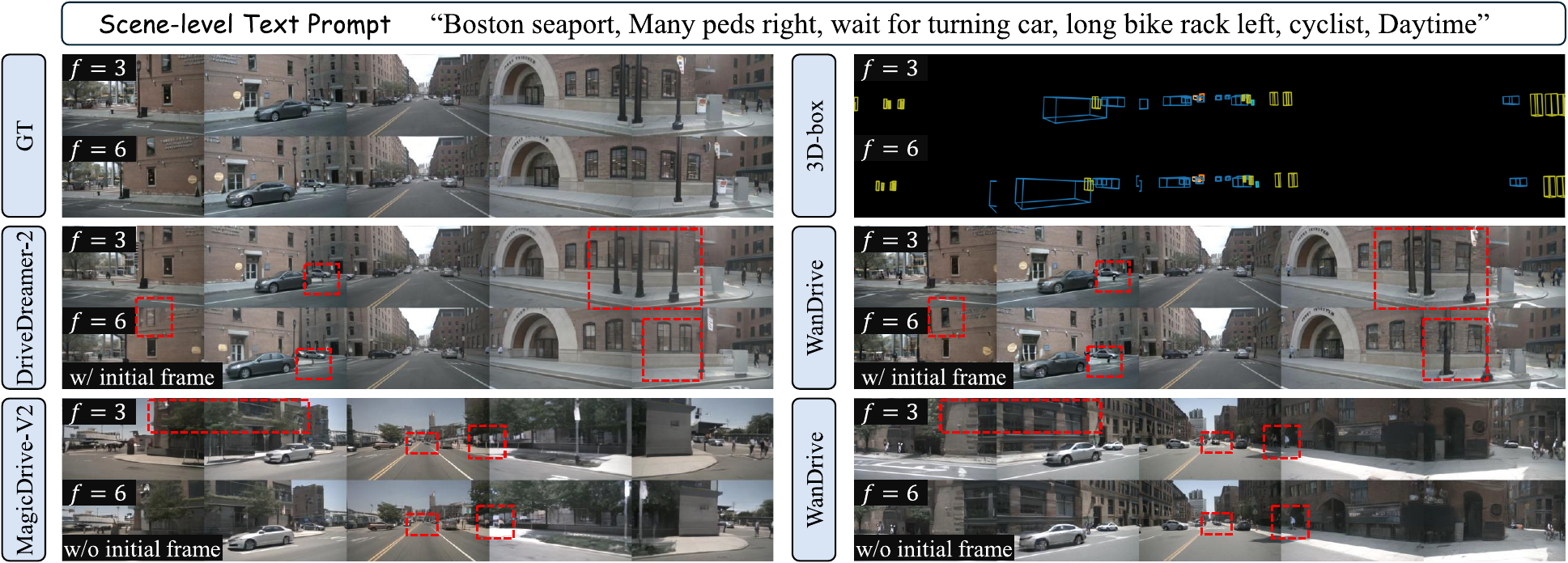}
    \caption{Qualitative comparison under two conditioning settings. The top row shows the ground-truth and 3D-box conditions. The middle row compares with initial-frame conditioning, while the bottom row compares under condition-only generation. WanDrive better preserves static scene details across views and time when an initial frame is provided, and more faithfully renders conditioned traffic participants without it. Red dashed boxes highlight representative differences.}
    \label{fig:quality}
\end{figure*}

\section{Experiments}
\subsection{Experimental Settings}

\paragraph{Dataset}
We evaluate WanDrive on nuScenes~\cite{caesar2020nuscenes}, a large-scale autonomous-driving dataset containing 1,000 driving scenes. Each scene spans approximately 20 seconds and provides synchronized recordings from six surrounding cameras. We adopt the official split of 700 scenes for training, 150 for validation, and 150 for testing.

\paragraph{Metrics}
For generation quality, we compute $\mathrm{FVD}_{\mathrm{multi}}$ \cite{unterthiner2018towards} by pooling per-view I3D features across cameras, and $\mathrm{FID}_{\mathrm{multi}}$ \cite{parmar2022aliased} by pooling Inception-V3 features across frames and cameras. We evaluate WanDrive on the first 16 frames following the temporal window used by W-CODA \cite{chen2025eccv} and additionally report FVD over the full 61-frame sequence.
For controllability, we use temporal BEVFormer \cite{li2024bevformer} for the video-based evaluation, and CVT \cite{zhou2022cross} and BEVFusion \cite{liu2023bevfusion} for frame-based segmentation (mIoU) and detection, respectively. The real input frame is excluded from controllability scoring for the initial-frame-conditioned model.

\paragraph{Implementation Details}
WanDrive is initialized from pretrained Wan2.2-TI2V-5B. Training and validation clips contain 61 frames at 12 FPS, resized to $256\times448$, with scene-level prompts formed by concatenating nuScenes location, description, and time-of-day annotations. Keeping the pretrained backbone frozen, we train rank-32 LoRA \cite{hu2022lora} adapters in the self-attention, cross-attention, and FFN, alongside newly added cross-view attention, camera encoder, and FCC.
We train the initial-frame-conditioned and condition-only variants independently from the same checkpoint for 15k steps using AdamW with a learning rate of $5\times10^{-5}$. The BEV branch uses ego-centric $100\,\mathrm{m}\times100\,\mathrm{m}$ rasters at $1\,\mathrm{m}$ resolution, keeping up to 128 visible cells per camera. We train on 32 NVIDIA RTX PRO 5000 Blackwell GPUs with a per-GPU batch size of 1. During inference, the model generates 61 frames using 50 sampling steps.

\subsection{Comparison to Driving Video Generation SoTAs}
WanDrive is benchmarked against methods \cite{swerdlow2024street, gao2024magicdrive, wang2024driving, zhao2025drivedreamer, gao2025magicdrive, zhu2025worldsplat, jiang2026dive, chen2025unimlvg, wu2025drivescape, yang2023bevcontrol} in terms of both visual fidelity and conditioning accuracy.

\begin{table}[t]
\centering
\setlength{\tabcolsep}{4.8pt}
\renewcommand{\arraystretch}{1.1}
\begin{tabular}{lcccc}
\toprule
\multirow{2}{*}{\textbf{Method}}
& \multicolumn{2}{c}{\textbf{BEV Segmentation}}
& \multicolumn{2}{c}{\textbf{3D Object Detection}} \\
\cmidrule(lr){2-3}\cmidrule(lr){4-5}
& \textbf{Road$\uparrow$} & \textbf{Vehicle$\uparrow$} & \textbf{mAP$\uparrow$} & \textbf{NDS$\uparrow$} \\
\midrule
Real Data & 73.67 & 34.81 & 35.54 & 41.21 \\
\midrule
BEVGen     & 50.20 & 5.89 & -- & -- \\
BEVControl & 60.80 & 26.80 & -- & -- \\
MagicDrive & 61.05 & 27.01 & 12.30 & 23.32 \\
\midrule
Panacea    & 55.78 & 22.74 & 11.58 & 22.31 \\
Drive-WM   & 65.07 & 27.19 & -- & -- \\
DiVE       & \underline{68.16} & \textbf{30.50} & \textbf{25.75} & \textbf{33.61} \\
\midrule
\textbf{WanDrive}   & \textbf{68.91} & \underline{30.47} & \underline{19.72} & \underline{29.96} \\
WanDrive\textdagger & 70.19 & 30.93 & 20.90 & 30.77 \\
\bottomrule
\end{tabular}
\caption{Quantitative comparison of frame-based controllability on the nuScenes validation set. \textdagger: w/ initial frame.}
\label{tab:quantitative_results}
\end{table}

\begin{table*}[!htbp]
    \centering
    \setlength{\tabcolsep}{9.8pt}
    \begin{tabular}{l|ccccccc}
        \toprule
        \textbf{Version} & $\mathbf{FVD}_{\mathrm{multi}}\downarrow$ & $\mathbf{FID}_{\mathrm{multi}}\downarrow$ 
        & \textbf{mIoU$\uparrow$} & \textbf{mAP$\uparrow$} & \textbf{NDS$\uparrow$} & \textbf{Param.} & \textbf{Mem.} \\
        \midrule
        Shared Cross-Attn      & 41.8 & 13.46 & 27.93 & 17.55 & 25.30 & 8.7M & 39.5 GB/GPU\\
        Unified ControlNet     & \underline{24.7} & \underline{8.91} & \underline{29.27} & \underline{23.11} & \underline{29.86} & 2468.2M & 55.1 GB/GPU \\
        \midrule
        \textbf{WanDrive}      & \textbf{12.3} & \textbf{3.20} & \textbf{34.63} & \textbf{24.22} & \textbf{36.86} & 39.8M & 39.9 GB/GPU \\
        \bottomrule
    \end{tabular}
    \caption{Comparison with representative unified conditioning paradigms under the same backbone. Param. denotes the number of additional trainable parameters without cross-view attention, and Mem. reports the training memory per GPU.}
    \label{tab:injection}
\end{table*}

\begin{table}[!htbp]
    \centering
    \setlength{\tabcolsep}{5.5pt}
    \begin{tabular}{l|ccc}
        \toprule
        \textbf{Method} & $\mathbf{FVD}_{\mathrm{multi}}\downarrow$ & \textbf{mIoU$\uparrow$} & \textbf{mAP$\uparrow$} \\
        \midrule
        WanDrive               & 12.30 & 34.63 & 24.22 \\
        WanDrive w/o Dense     & 21.49 & 32.75 & 18.07 \\
        WanDrive w/o Sparse    & 13.80 & 34.12 & 22.16 \\
        WanDrive w/o BEV       & 12.95 & 33.68 & 24.12 \\
        \bottomrule
    \end{tabular}
    \caption{Ablation of the structure-specific branches in the Factorized Condition Controller. Each variant removes one branch while keeping the remaining branches unchanged.}
    \label{tab:branch}
\end{table}

\paragraph{Quantitative Results.}
As summarized in Table~\ref{tab:generation_comparison}, WanDrive achieves competitive $\mathrm{FVD}_{\mathrm{multi}}$ under both condition-only and initial-frame-conditioned settings. While the condition-only FID of WanDrive is less competitive, initial-frame conditioning yields substantially better visual fidelity and temporal coherence. On the same generated clips, the 61-frame $\mathrm{FVD}_{\mathrm{multi}}$ is 25.6 with initial-frame conditioning and 93.0 with condition-only generation.
Under the W-CODA protocol, Table~\ref{tab:controllability} shows that WanDrive effectively preserves road topology and object-level geometry. The frame-based evaluation in Table~\ref{tab:quantitative_results} shows that WanDrive achieves competitive BEV segmentation scores among the listed methods. In particular, the leading road mIoU, together with the BEV ablation in Table~\ref{tab:branch}, supports the effectiveness of the BEV branch in preserving road topology.

\paragraph{Qualitative Results.}
Fig.~\ref{fig:quality} compares WanDrive with existing methods under both initial-frame-conditioned and condition-only settings. With an initial frame, WanDrive more faithfully propagates appearance information across views and time, preserving fine-grained static details such as roadside lamps, fire hydrants, and building-window structures. Under condition-only generation, WanDrive follows the structured controls more accurately, successfully rendering distant vehicles and pedestrians while maintaining their consistency. These results suggest that the factorized controller improves both appearance preservation and condition adherence under different generation settings.

\subsection{Ablation Study}
We conduct ablation studies to examine the effectiveness of factorized conditioning, branch contributions, and injection depth, and provide qualitative motivation for BEV interaction design.
Tables 4--6 use the initial-frame-conditioned model, and controllability metrics follow the W-CODA protocol.

\paragraph{Comparison with Unified Conditioning.}
We compare WanDrive with two unified conditioning paradigms under the same backbone, conditioning inputs, and training protocol. Each condition is processed by its corresponding encoder. Shared Cross-Attention concatenates all condition tokens into a single attention interface, whereas the unified ControlNet copies backbone Blocks 16--30 and injects residual outputs into each corresponding backbone block. As shown in Table~\ref{tab:injection}, WanDrive achieves the best quality and controllability with only 39.8M additional parameters and 39.9\,GB peak training memory per GPU. Compared with the unified ControlNet, it reduces additional parameters by 98.4\% and peak memory by 27.6\%, demonstrating the effectiveness and efficiency of structure-matched conditioning.

\paragraph{Ablation of Factorized Condition Branches.}
We evaluate each branch by removing it individually from the FCC. When ablating the dense branch, the foreground mask derived from box projection is retained for the BEV foreground gate. As shown in Table~\ref{tab:branch}, all ablations degrade generation quality or controllability, confirming their complementary roles. Removing the dense branch causes the largest degradation, highlighting the importance of view-aligned spatial grounding. Removing the sparse branch weakens dynamic-object control, whereas removing the BEV branch mainly affects road-topology accuracy with only a minor impact on detection mAP, consistent with its intended role.

\begin{table}[!htbp]
    \centering
    \setlength{\tabcolsep}{4.8pt}
    \begin{tabular}{l|cccc}
        \toprule
        \textbf{Layer} & $\mathbf{FID}_{\mathrm{multi}}\downarrow$ & $\mathbf{FVD}_{\mathrm{multi}}\downarrow$ & \textbf{mIoU$\uparrow$} & \textbf{mAP$\uparrow$} \\
        \midrule
        Block-5      & 144.91 & 478.25 & 3.81 & 1.77 \\
        Block-15     & 3.20 & 12.30 & 34.63 & 24.22 \\
        Block-25     & 3.97 & 15.06 & 22.78 & 15.91 \\
        \bottomrule
    \end{tabular}
    \caption{Effect of the Factorized Condition Controller injection depth. Each variant injects the controller residual once at the indicated transformer block.}
    \label{tab:scope}
\end{table}

\paragraph{Effect of Injection Depth.}
We further investigate the effect of injecting the FCC at different depths of the transformer. As shown in Table~\ref{tab:scope}, injecting the residuals at Block-15 achieves the best generation quality and controllability. Injecting the controller at the early Block-5 severely degrades all metrics, suggesting that strong structured modulation at a shallow stage disrupts latent features. In contrast, injection at the late Block-25 preserves reasonable visual quality but decreases metrics, indicating that the remaining transformer blocks are insufficient to fully integrate the structured controls.

\begin{figure}[!htbp]
    \centering
    \includegraphics[width=\columnwidth]{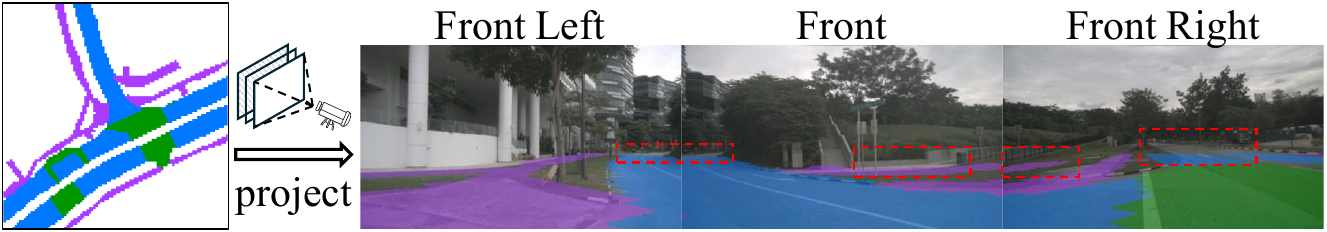}
    \caption{Limitation of projecting a two-dimensional HD map into camera views. Red boxes mark where the projected map boundaries misalign with the visible road boundaries.}
    \label{fig:bev}
\end{figure}

\paragraph{Motivation for BEV Injection.}
Our initial design, inspired by CogDriving \cite{lu2024seeing}, projected HD maps into camera views and injected the resulting maps through a dense residual branch. As shown in Fig.~\ref{fig:bev}, the lack of elevation information and planar-ground assumption can cause projection errors, especially on slopes, which are amplified when used as pixel-level residual guidance. We therefore introduce a dynamic ego-centric BEV memory that preserves metric road topology and retrieves view-relevant features through visibility filtering and geometry-biased attention, without requiring pixel-aligned view-space projections.

\section{Conclusion}
In this paper, we present WanDrive, a factorized conditioning framework that matches heterogeneous driving controls with specialized dense, sparse, and BEV branches. Experiments demonstrate that WanDrive achieves strong generation quality and controllability with low adaptation overhead. Future work will extend the sparse object representation beyond box trajectories by incorporating fine-grained pose and motion cues to capture subtle object dynamics better.

\section*{Acknowledgments}
This work is supported in part by the Science and Technology Commission of Shanghai Municipality under Grant No.25511106200. 

\bibliography{aaai2027}


\end{document}